\documentclass[a4paper,10pt,twocolumn,twoside]{article}
\usepackage{ISARC}
\begin{document}
\raggedbottom

\linespread{0.5}

\title{Modular Information Contracts for Robotic Construction Tasks}

\author{Panagiotis Petropoulakis$^{1,2}$,
Tamira Wrabel$^{1,2}$,\\
Mohammad Reza Kolani$^{1,2}$,
Sebastian Esser$^{1,2}$,\\
Suhyung Jang$^{1,2}$,
Andr\'e Borrmann$^{1,2}$,
and Alois Christian Knoll$^{3}$}

\affiliation{
$^{1}$School of Engineering and Design,
Technical University of Munich, Germany\\
$^{2}$Georg Nemetschek Institute,
Technical University of Munich, Germany\\
$^{3}$School of Computation, Information and Technology,
Technical University of Munich, Germany\\
}

\email{\shortstack[c]{%
\href{mailto:panagiotis.petropoulakis@tum.de}{panagiotis.petropoulakis@tum.de}\quad
\href{mailto:tamira.wrabel@tum.de}{tamira.wrabel@tum.de}\\[2pt]
\href{mailto:mohammadreza.kolani@tum.de}{mohammadreza.kolani@tum.de}\quad
\href{mailto:sebastian.esser@tum.de}{sebastian.esser@tum.de}\\[2pt]
\href{mailto:suhyung.jang@tum.de}{suhyung.jang@tum.de}\quad
\href{mailto:andre.borrmann@tum.de}{andre.borrmann@tum.de}\\[2pt]
\href{mailto:k@tum.de}{k@tum.de}%
}}
\maketitle
\thispagestyle{fancy}
\pagestyle{fancy}

\begin{abstract}
Integrating heterogeneous robots into construction workflows requires connecting construction information with robot-specific capabilities, tasks, and operational requirements. Rigid information structures are difficult to adapt as new robots and task types are introduced, while available information may be incomplete or inconsistent. To address these limitations, this paper proposes a set of modular information contracts that form the core of a task-centric extension to the Information Backbone for Robotic Construction (IBRC). These contracts facilitate adaptability and extensibility. Configurable information-resolution policies support the controlled resolution of information gaps. Layered validation and static screening identify inconsistencies across related contracts and unresolved task-specific execution prerequisites. The framework further connects execution feedback and observations with task-specific verification criteria, distinguishing reported completion from evidence-supported outcomes. The proposed framework is evaluated through controlled offline experiments, complemented by initial integration with the IBRC and robotic applications involving a Clearpath Husky A200 mobile manipulator and an autonomous tower crane. Supplementary materials are available in \href{https://petropoulakispanagiotis.github.io/construction-robotics-task-contracts/} {the project repository}.
\end{abstract}
\par

\section{Introduction}
\label{sec:introduction}

Unlike structured manufacturing environments, construction projects involve changing site conditions and heterogeneous robotic systems \cite{xu2026review}. Despite these challenges, the construction industry is increasingly exploring robotic technologies to improve productivity and working conditions while automating construction activities. Examples include cable-driven robots for the installation of prefabricated ceiling elements \cite{jeziorek2025cable}. As these systems differ in their hardware, capabilities, operating contexts, and task requirements, integrating new robots and applications requires flexible information representations while preserving shared structures and enabling consistency checks.

Building Information Modeling (BIM) provides structured information about building elements, resources, and spatial relationships \cite{sacks2025bim}. Related information models refine this foundation for particular construction processes, while Semantic Web technologies offer complementary means of expressing and linking information. The Resource Description Framework (RDF) represents information as interconnected graph statements; vocabularies and ontologies specify domain concepts and relationships \cite{w3c2014rdfprimer}. 

However, construction semantics alone do not provide all the information required for robotic task assignment, execution, and outcome verification. For task assignment, the required capabilities must be checked against those of the available robots. For execution, a semantic space reference may need to be resolved to a compatible map, coordinate frame, and navigation goal, while robot-specific constraints and operational prerequisites must be considered. These information requirements vary across robots and task types, and the available information may be incomplete, outdated, or inconsistent. Finally, assessing task completion requires execution feedback and corresponding evidence to determine whether the intended physical outcome has been achieved. 

To address these challenges, this paper proposes a set of modular, versioned information contracts that form the core of a task-centric extension to the recently introduced Information Backbone for Robotic Construction (IBRC) \cite{Borrmann:2026:ISARC,wrabel2026ibrc}. These contracts connect construction information with robot configurations, capabilities, environmental resources, and task-specific requirements, supporting information exchange across heterogeneous robotic systems. Configurable resolution policies support the completion of missing information, while layered validation and static screening identify inconsistencies and unresolved execution prerequisites. Task-specific verification criteria are linked to execution feedback and observations to distinguish reported completion from evidence-supported outcomes. The proposed contracts define the information required for task assignment, execution, and outcome verification, while the associated processing methods assess this information without replacing robot-local execution and safety functions.

In the context of the proposed concept, three research questions are formulated:
\begin{itemize}[noitemsep, topsep=2pt,
                partopsep=0pt, parsep=0pt]
    \item RQ1: How can modular information contracts represent heterogeneous construction robots and tasks while preserving shared information structures and accommodating robot- and task-specific requirements?

    \item RQ2: How can configurable information resolution, layered validation, and static screening address missing information, identify inconsistencies, and assess task-specific execution prerequisites?

    \item RQ3: How can task-specific verification requirements be connected with execution feedback and physical observations to distinguish reported completion from evidence-supported task outcomes?
\end{itemize}
\section{Related work}
\label{sec:related-work}

Related research addresses construction information semantics, robotic task representations, and execution information exchange. These research directions provide foundations for robotic task assignment, execution, and outcome verification.

\subsection{Construction information modeling and semantics}
\label{sec:related-semantics}

Construction information models provide structured representations of the built environment and support information exchange across construction processes. Building Information Modeling (BIM) organizes building entities, properties, and relationships \cite{sacks2025bim}. RDF-based ontologies express complementary semantics. The Building Topology Ontology (BOT) represents building spaces and topological relationships \cite{rasmussen2020bot}. The Agents in Construction (AiC) ontology \cite{custovic2026aic} focuses on construction agents, their capabilities, operational states, and interactions with processes and resources. Bahreini et al. \cite{bahreini2024obrnit} develop ontology-based representations for BIM-supported robotic navigation and inspection.

These contributions demonstrate the diversity of construction information models and context-dependent information requirements. However, a reference to a building element or space does not automatically establish an executable robot goal, environmental compatibility, or compliance with task-specific operational requirements.

\subsection{Robotic task representation and integration}
\label{sec:related-tasks}

Research on BIM-to-robot integration investigates how construction requirements can be prepared and communicated to robotic systems. Li et al. \cite{li2026planning} introduce a Construction Robot Schema (CRS) comprising 56 attributes for construction-robot planning. Zhu et al. \cite{zhu2024rcan} link BIM-based smart components and construction activities with Robot Operating System (ROS) through Robot Construction Action Nodes (RCANs). McClymonds et al. \cite{mcclymonds2026bim} connect task planning, decomposition, and information exchange in a masonry case study involving human construction and robot-assisted documentation.

Beyond construction, Gargioni \cite{gargioni2026rtsf} proposes the vendor-independent Robot Task Specification Format (RTSF), supporting JSON Schema and semantic validation, task flow, and portability across robotic manipulators. 

Together, these developments advance the structured representation of robotic task information. When applied across heterogeneous systems, an important challenge is maintaining consistency between separately managed robot configurations, capabilities, environmental resources, and task specifications, particularly when information is incomplete or revised independently.

\subsection{Task execution and monitoring}
\label{sec:related-closed-loop}

At the task-execution level, ROSPlan \cite{cashmore2015rosplan} integrates symbolic task planning with ROS-based execution. It maintains a knowledge base of the environment state and uses the Planning Domain Definition Language (PDDL) to generate planning problems and action sequences. Planned actions are dispatched to ROS controllers, with execution feedback supporting state updates and replanning. EzSkiROS \cite{rizwan2025ezskiros} supports early detection of inconsistencies between robot capabilities, world-model assumptions, and skill implementations, facilitating more reliable task execution.

In construction-oriented digital twins, Kirner et al. \cite{kirner2026affordance} use semantic knowledge graphs for LLM-supported discovery and interaction with ROS~2 modules. Their approach enables access to module capabilities and interfaces without predefined tool definitions.

Touil et al. \cite{touil2026wooddt} develop a real-time digital twin for automated wood-framing, integrating ROS, simulation, and machine control data. They experimentally evaluate synchronization and latency between the physical machine and its virtual representation.

Despite advances in structured information exchange, task execution, and operational monitoring, reported task completion does not necessarily confirm the intended physical outcome. For example, in a material transport task, the robot reaching its destination does not establish that the intended payload has been delivered to the specified location. Assessing such outcomes therefore requires task-specific verification criteria and corresponding evidence. Missing, outdated, or contradictory evidence must not be interpreted as confirmed success.
\section{Methodology}
\label{sec:methodology}

The proposed framework extends the Information Backbone for Robotic Construction (IBRC) \cite{wrabel2026ibrc} with modular, versioned information contracts. These contracts form the core of the framework, supported by Information Resolution, Layered Validation and Static Screening, and Outcome Verification.

\subsection{Information contracts and design principles}
\label{sec:information-contracts}

Drawing on principles of contract-based system design \cite{benveniste2018contracts}, we define a set of information contracts tailored to construction robotics. Their modular design accommodates robot- and task-specific requirements while preserving shared information structures and supporting new robot configurations and task types.

Each \emph{information contract} consists of a versioned schema and associated domain requirements. The schema defines the expected fields, types, constraints, and references, while a contract instance contains the corresponding robot, environment, task, or verification information. Schema versions identify the applicable contract definitions, whereas instance identifiers and revisions support traceability and consistency checks across related instances.

Information contracts are distinct from communication messages: a message may carry a contract instance in its payload, whereas the contract defines the expected information structure and requirements. A \emph{task contract} specifies the requested operation and its requirements rather than the robot-side procedure used to execute it.

The \emph{Contract Library} maintains the JSON Schemas developed in this work, together with shared constraints, domain-specific rules, and policies. Its modular structure supports new contract types and schema versions while preserving existing definitions and specifying compatibility requirements.

The schemas developed in this work use JSON Schema Draft 2020-12  for structural validation, complemented by domain-specific rules. This approach supports the existing message-oriented IBRC interfaces and lightweight robot-side integration. RDF-based approaches offer complementary representations of semantic information \cite{w3c2014rdfprimer}. Rather than transforming robot messages into RDF graphs, the proposed framework links construction information through explicit references to external BIM models and semantic resources without assuming ontology alignment or semantic reasoning.

\subsection{Framework architecture and information flow}
\label{sec:framework-architecture}

\begin{figure*}[!t]
    \centering
    \includegraphics[width=0.62\textwidth]
    {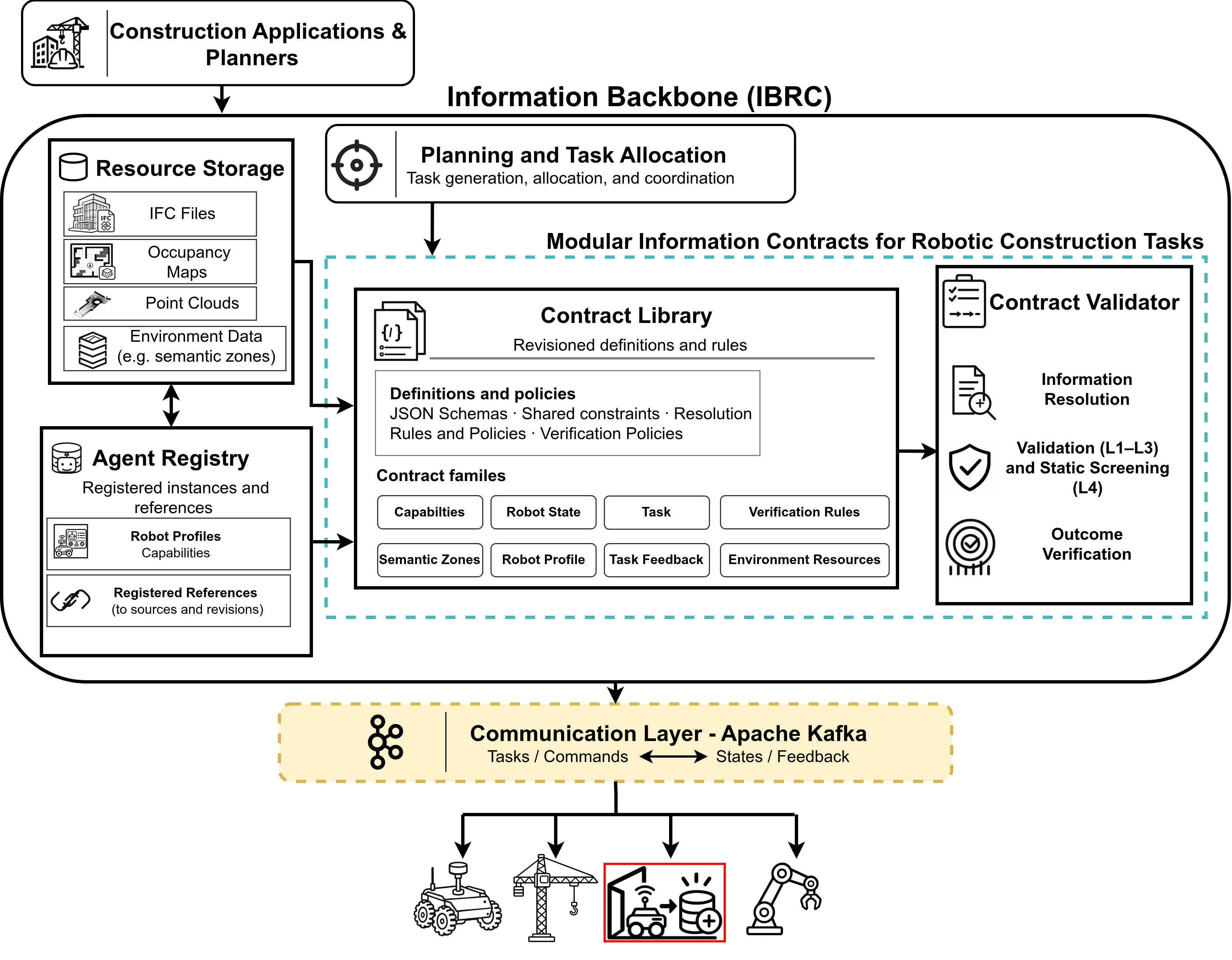}
    \caption{Architecture of the proposed contract-based
extension to the IBRC, illustrating its main components.}
    \label{fig:backbone-architecture}
\end{figure*}

Figure~\ref{fig:backbone-architecture} illustrates the contract-based extension of the IBRC. \emph{Construction Applications and Planners} provide tasks, while \emph{Planning and Task Allocation} supports task generation, allocation, and coordination. The architecture distinguishes contract definitions, registered information instances, supporting digital resources, and methods for information resolution, validation, and outcome verification.

\emph{Resource Storage} maintains digital assets, including BIM models, occupancy maps, and supporting environment data. The \emph{Agent Registry} maintains registered, revisioned robot profiles, capabilities, operating contexts (e.g., terrain conditions), and references to associated information resources. These references identify relevant resources and revisions without duplicating the underlying assets.

The \emph{Contract Validator} integrates three complementary information-processing methods. First, \emph{Information Resolution} addresses selected information gaps using approved sources or explicitly permitted defaults. The applicable policy constrains these operations, and the resulting contract instances are revalidated. Unresolved requirements are not assumed to be satisfied.

Second, Layered Validation and Static Screening assesses prepared contract instances in four stages, summarized in Table~\ref{tab:validation-layers}. The first three stages check schema conformance, internal data constraints, and relationships between contract instances, respectively. The fourth uses the available declarations and validation findings to identify known task blockers or prerequisites requiring further information.

\begin{table}[!t]
\centering
\caption{Offline validation and static screening.}
\label{tab:validation-layers}

\normalsize
\setlength{\arrayrulewidth}{0.5pt}
\setlength{\tabcolsep}{6pt}
\renewcommand{\arraystretch}{1.18}

\begin{tabularx}{\columnwidth}{@{\hspace{3pt}}
    >{\raggedright\arraybackslash}p{0.34\columnwidth}
    >{\raggedright\arraybackslash}X
    @{\hspace{3pt}}}
\hline
\textbf{Stage} & \textbf{Assessment scope} \\
\hline
L1: Structural validation &
JSON Schema conformance: required fields, types, and value constraints. \\
L2: Local data validation &
Mathematical and domain-specific consistency within individual contracts. \\
L3: Cross-contract validation &
Reference resolution and consistency across related contract instances. \\
L4: Static screening &
Identification of task-specific execution blockers and unresolved prerequisites. \\
\hline
\end{tabularx}
\end{table}

For example, a transport task can satisfy its JSON Schema (L1) yet contain an invalid goal orientation (L2), refer to a carrier not declared for the assigned robot (L3), or exceed the carrier's declared mass limit (L4). If the payload mass is unknown, the corresponding prerequisite remains unresolved rather than being treated as compatible. These checks concern declared information, not measured physical accuracy or permission to execute.

Third, \emph{Outcome Verification} evaluates whether reported task completion is supported by the required execution-linked evidence. \emph{Verification Rules} define expected outcomes and acceptance criteria, while \emph{Verification Policies} specify required checks and their application at execution checkpoints. For example, reaching a transport destination does not independently confirm successful material delivery; additional evidence is required to verify that the intended material has been unloaded at the destination, including in cases of human-assisted unloading.

The \emph{Communication Layer} connects heterogeneous robotic platforms to the IBRC through Kafka-based information exchange \cite{wrabel2026ibrc}. ROS~2--Kafka adapters translate tasks, commands, robot states, and execution feedback between shared messages and robot-specific interfaces.

\begin{figure*}[!t]
    \centering
    \includegraphics[width=0.62\textwidth]
    {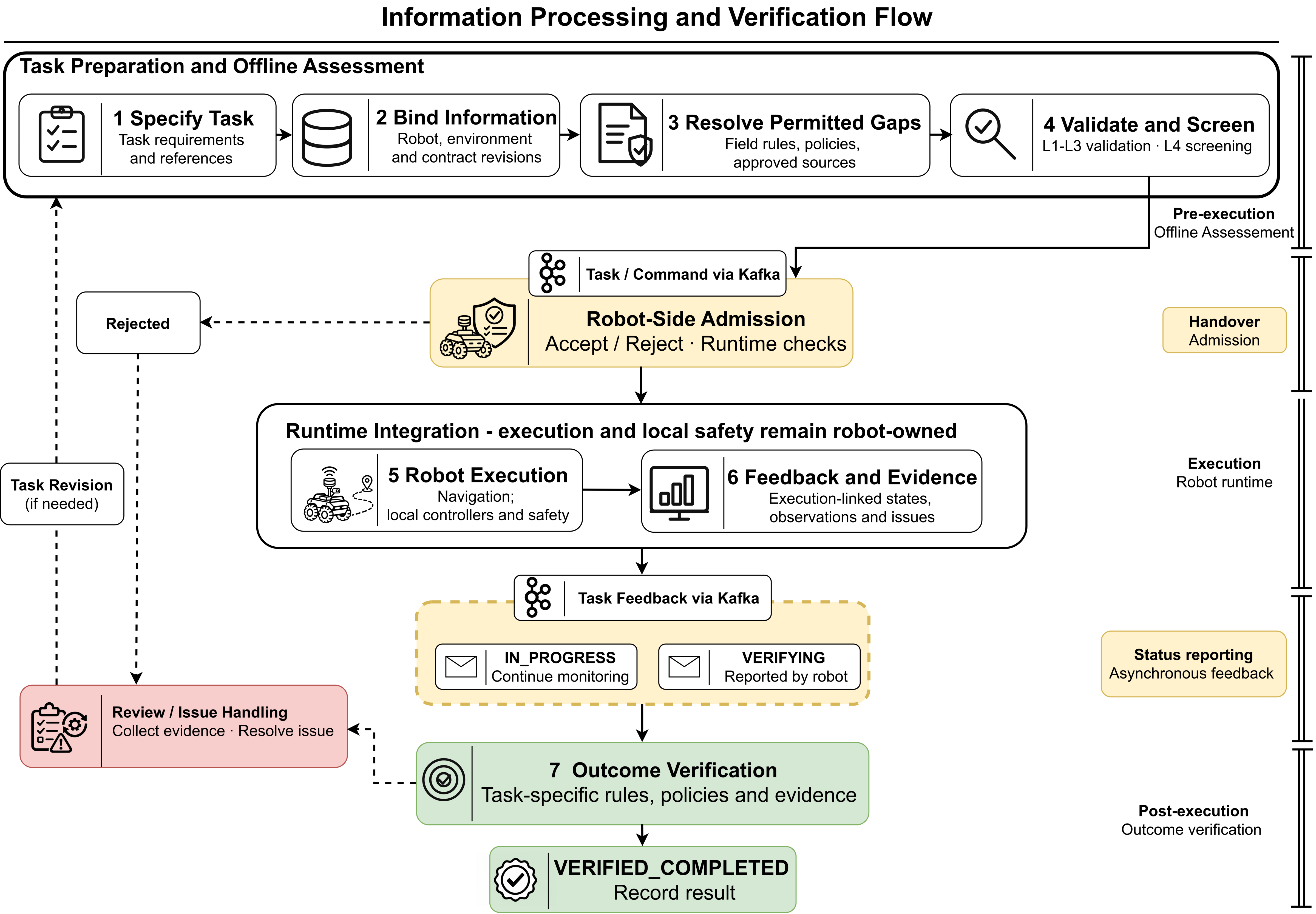}
\caption{Information flow from task preparation and validation
to robot-side execution and outcome verification.}
    \label{fig:backbone-flow}
\end{figure*}

Figure~\ref{fig:backbone-flow} represents the information-processing sequence. Construction applications first specify a task describing the intended operation (Step~1). The task is then associated with the relevant robot, environment, and contract information through explicit identifiers and revisions (Step~2). Where information is incomplete, Information Resolution (Step~3) may retrieve missing properties from approved sources or apply explicitly permitted defaults according to configurable resolution policies (\texttt{STRICT}, \texttt{ASSISTED}, or \texttt{FLEXIBLE}), as described in Section~\ref{sec:information-resolution}.

\emph{Layered Validation and Static Screening} (Step~4) applies L1--L3 to the prepared contract instances and uses their findings for conservative L4 task screening. Inconsistencies and unresolved prerequisites are reported before the \emph{Task Dispatcher} (an IBRC service) sends the task to the robot.

Following offline validation and static screening, tasks that satisfy the applicable information requirements can be handed over to the robotic system through the Communication Layer. Before execution, the robot-side admission process checks current operational prerequisites. Contract validation alone does not authorize physical motion. Rejected tasks or unresolved prerequisites are reported for further review.

Once admitted, the task is executed under local controllers and safety mechanisms (Step~5). Execution states, observations, issues, command acknowledgments, and associated evidence are communicated in Step~6.

During execution, the robot reports progress, observations, and execution states through \emph{Task Feedback}. Reported completion indicates the completion of required execution stages but does not independently establish the intended physical outcome. Outcome Verification (Step~7) assesses the associated evidence against task-specific Verification Rules and Verification Policies. Individual checks return \texttt{PASS}, \texttt{FAIL}, or \texttt{UNKNOWN}, with the latter indicating missing, insufficient, or contradictory evidence.

Reported completion with satisfied verification policy requirements and no blocking issues results in \texttt{VERIFIED\_COMPLETED}. Insufficient evidence may result in \texttt{REPORTED\_COMPLETE\_UNVERIFIED}, whereas inconsistencies between reported observations and task expectations result in \texttt{REPORTED\_OBSERVATION\_CONFLICT}. Confirmed blocking failures result in \texttt{FAILED}. Unresolved outcomes are subject to further assessment or issue handling.

\subsection{Examples of information contracts}
\label{sec:information-contract-examples}

The following contract families support heterogeneous robot configurations and tasks. \emph{Robot Profile} describes hardware, subsystems, sensors, attachments, carriers, and physical limits. It complements existing robot descriptions with task-relevant information, including derived properties (e.g., manipulator workspace limits) and references to URDF models and calibration files. A separately revisioned \emph{Operating Context} describes operational conditions (e.g., terrain). The \emph{Robot Capabilities} contract specifies supported functions and dependencies, while \emph{Robot State} reports time-stamped operational and subsystem observations.

For the environment, \emph{Semantic Zones} associate building spaces with operational regions and permitted activities. \emph{Environment Resources} identify map assets, while \emph{Spatial Registrations} describe relationships between coordinate frames. External BIM references are maintained without assuming automatic semantic mapping.

\emph{Task} contracts connect intended operations to robot capabilities, spatial resources, and verification requirements. Navigation tasks define goals, transport tasks define loading and delivery requirements, and inspection tasks specify sensing or analysis requirements. Composite tasks describe task dependencies. \emph{Commands} request execution-state changes, while Task Feedback records progress, observations, and issues for individual execution attempts.

Verification Rules define expected outcomes and acceptance criteria. Verification Policies associate checks with execution checkpoints and required evidence, while \emph{Issue Policies} describe responses to execution problems.

\subsection{Configurable information resolution}
\label{sec:information-resolution}

Information Resolution enables the controlled completion of selected missing contract properties from approved sources or explicitly permitted defaults. It does not infer unobserved physical facts. Configurable resolution policies determine which operations are permitted without modifying the underlying contract schemas.

Three resolution modes are provided. \texttt{STRICT} requests missing information from an authoritative source without automatically supplying values. \texttt{ASSISTED} additionally permits retrieval from configured registry and file sources. \texttt{FLEXIBLE} further allows reviewed templates, constants, enumerated defaults, and explicit \texttt{UNKNOWN} values for selected properties. These operations are constrained by contract-specific resolution rules. Optional properties are not automatically completed and require explicit selection for resolution. A default resolution policy can also be combined with field-level overrides.

For example, if a robot profile reference is missing, \texttt{ASSISTED} resolution may retrieve a matching registered profile from the Agent Registry. Under \texttt{FLEXIBLE}, an explicitly approved default or last active profile may be selected, provided its applicability and revision are verified.

\subsection{Execution feedback, evidence, and verification}
\label{sec:execution-verification}

The framework distinguishes reported execution from verified task completion. Task Feedback provides information through \texttt{stage}, \texttt{observation}, and \texttt{issue} events, representing progress, measurements or results, and operational problems, respectively. Event, task, and execution identifiers, together with timestamps, support traceability across individual attempts.

Navigation feedback may report goal-position and orientation errors, while loading observations in material transport may describe payload presence, type, or quantity. Inspection feedback may include sensor data references or vision-language model (VLM) outputs. These observations must be evaluated against explicit verification requirements rather than independently establishing task success.

Verification is organized through Robot Capabilities, Verification Rules, and Verification Policies. Robot Capabilities declare available evidence providers, supported checks, and associated verification methods through \texttt{verification\_support}. These declarations identify potential evidence sources rather than establish that verification requirements are satisfied.

Verification Rules define expected outcomes, acceptance criteria, and tolerances. Verification Policies specify execution checkpoints, required robot or human verifiers, dependencies, and handling levels: \texttt{blocking} prevents progression or outcome acceptance when a requirement is unmet; \texttt{review\_required} requires authorized review where permitted; and \texttt{advisory} records findings without independently blocking progression or outcome acceptance.

\section{Implementation and evaluation}
\label{sec:experimental-validation}

The framework is implemented as a modular Python library containing versioned JSON Schemas, validation methods, information-resolution policies, and outcome verification. A lightweight GUI supports contract loading, validation, and inspection. The evaluation is based on controlled offline cases, complemented by initial integration with the IBRC and physical robot experiments.

\subsection{Offline evaluation}
\label{sec:implementation-setup}

A total of 250 controlled offline cases evaluate structural and local validation (E1, 100 cases), cross-contract compatibility (E2, 50 cases), information resolution (E3, 50 cases), and outcome verification (E4, 50 cases). The cases were constructed from representative contract instances by introducing targeted modifications, including invalid values, incompatible references, missing information, and insufficient or conflicting evidence. Valid control cases were included where applicable. Expected decisions, relevant diagnostic findings, and selected resolved values were specified before evaluation according to the applicable contract constraints and policies. These expectations were defined independently of the outputs of the evaluated methods.

In E1, JSON Schema validation alone (L1) detected 25 of 75 predefined invalid cases. Additional deterministic local checks (L2) detected all 75, while preserving all 25 valid controls. The cases included non-normalized quaternions and contradictory robot states, such as a robot reported as stopped while having a non-zero velocity.

In E2, local validation (L1--L2) did not detect the 36 predefined cross-contract incompatibilities. The combined cross-contract validation and static screening (L3--L4) identified all 36 incompatibilities and classified the remaining 14 unresolved cases as \texttt{REVIEW\_REQUIRED}. These cases addressed robot identities, capabilities, carriers, zone permissions, map frames, and missing critical information. L3 and L4 were evaluated jointly, without a separate ablation of L3.

In E3, compared with validation without automatic information resolution, all 50 resolution decisions and resulting contract assessments matched the predefined expectations across \texttt{STRICT}, \texttt{ASSISTED}, and \texttt{FLEXIBLE}. In all 30 cases without authorized information sources, the corresponding missing values remained unresolved.

In E4, 42 verification-gate cases and eight task-outcome cases evaluated whether reported completion was supported by the required evidence. Compared with a baseline accepting reported \texttt{COMPLETED}, the proposed methods prevented acceptance in all 44 cases not satisfying the verification requirements and correctly accepted six cases with sufficient synthetic evidence at the policy-gate level.

Additionally, five competency questions (CQ1--CQ5) evaluated whether representative information needs could be expressed and traced across robot, environment, task, and verification contracts. All five produced their predefined expected answers.

These results characterize the behavior of the proposed methods for the selected cases without establishing statistical accuracy, general representational completeness, runtime readiness, or physical verification reliability.

\subsection{Integration with the Information Backbone}
\label{sec:ibrc-integration}

The IBRC \cite{wrabel2026ibrc} connects Planning and Task Allocation with heterogeneous robots through a Kafka-based Communication Layer. Its communication architecture, adapters, and execution protocol are described in a companion paper \cite{Wrabel2026Kafka}.

The Contract Library is integrated into the Task Dispatcher rather than deployed separately. Before publication, task payloads are validated against applicable contract definitions, registered agent capabilities, and referenced resources through the Agent Registry and Resource Service. Rejected tasks are not published to Kafka.

Communication messages contain an independently versioned header and payload, with the latter carrying the contract instance. The Task Dispatcher assigns a unique execution identifier to each attempt, enabling the Execution Monitor to associate feedback with the corresponding task and revision.

The integration of the proposed framework is investigated using two heterogeneous robotic platforms: a Clearpath Husky A200-based mobile manipulator and a laboratory-scale autonomous tower crane \cite{Kolani:2025:RobotizedTowercrane}. Both platforms use a common Kafka adapter implementation with robot-specific ROS~2 configurations. An optional Husky module supports observation mappings, Robot State assembly, and selected contract checks in shadow mode without modifying execution behavior.

Robots report \texttt{VERIFYING} upon completing local execution, providing the transition point for Outcome Verification. Until its full integration, the Execution Monitor treats this state as reported completion rather than evidence-supported success.

Further integration requires completing robot-specific contract registrations, extending cross-contract validation and static screening, and incorporating Information Resolution and Outcome Verification.

\subsection{Physical robot experiments}
\label{sec:physical-evaluation}

Experiments involved individual Husky navigation tasks and collaborative material transport. In the collaborative scenario, the Husky navigates to a loading position, the crane places the payload onto the Husky and withdraws its hook, and the Husky transports the material to the delivery position for human-assisted unloading.

Two collaborative workflows comprising ten tasks (six crane and four Husky tasks) were completed in 225\,s and 207\,s, respectively, in the prescribed task order. Two Husky return tasks were stopped, and 36 sessions were aborted during setup. Median execution times were 56\,s for the crane and 31\,s for the Husky. Further details are provided in \cite{Wrabel2026Kafka}.

Task acknowledgments, robot states, and execution feedback were collected using execution identifiers. Task readiness, reported arrival at the handover position, and execution dependencies were monitored. These experiments illustrate the applicability of shared information contracts across heterogeneous robots and provide a basis for outcome verification, which is not yet fully integrated.
\section{Discussion and conclusion}

This work presented a task-centric extension to the Information Backbone for Robotic Construction (IBRC) based on modular, versioned information contracts. These contracts connect construction resources, robot configurations, capabilities, operational states, tasks, and verification requirements while accommodating robot- and task-specific information needs. The competency questions demonstrated the applicability of shared contract structures across representative robot configurations and task types. The offline evaluation showed controlled resolution of information gaps, detection of inconsistencies and incompatible task requirements, and rejection of unsupported completion claims using synthetic evidence. Physical experiments involving a Clearpath Husky A200 mobile manipulator and an autonomous tower crane illustrated heterogeneous connectivity through the existing ROS~2--Kafka infrastructure. The experiments demonstrated execution traceability and the availability of robot feedback for task-specific verification.

Future work will focus on completing the end-to-end integration within the IBRC and extending the experimental evaluation to additional robotic platforms, task types, and operational scenarios. Particular attention will be given to physical evidence-based verification, multi-robot task dependencies, shared-resource coordination, navigation-map transitions, and revalidation during task recovery and reassignment.

\section{Acknowledgments}
We gratefully acknowledge the support of the German Research Foundation (DFG) for funding the project under grant FOR 5672, subproject A ”Generic framework for simulating and executing robotized construction”, grant number 517965147.

\bibliography{ISARC}

\end{document}